\documentclass[runningheads]{llncs}
\usepackage[T1]{fontenc}
\usepackage{float}
\usepackage{graphicx,verbatim,amsmath,amssymb}
\usepackage{booktabs} % 用来画三线表的
\usepackage[table,xcdraw]{xcolor} % 用来处理表格里的颜色的
\usepackage{hyperref}
\usepackage{svg}
\usepackage{url}
\usepackage{color}

\newcommand{\method}[1]{\par\smallskip\noindent\textbf{#1.}~}
\begin{document}
\title{CARE: Clinically Aligned Retrieval Evidence for Consistent Radiology Report Generation}
\titlerunning{CARE: Clinically Aligned Retrieval Evidence}
%\titlerunning{Abbreviated paper title}
% If the paper title is too long for the running head, you can set
% an abbreviated paper title here
%
\begin{comment}  %% Removed for anonymized MICCAI submission
\author{First Author\inst{1}\orcidID{0000-1111-2222-3333} \and
Second Author\inst{2,3}\orcidID{1111-2222-3333-4444} \and
Third Author\inst{3}\orcidID{2222--3333-4444-5555}}
%
\authorrunning{F. Author et al.}
% First names are abbreviated in the running head.
% If there are more than two authors, 'et al.' is used.
%
\institute{Princeton University, Princeton NJ 08544, USA \and
Springer Heidelberg, Tiergartenstr. 17, 69121 Heidelberg, Germany
\email{lncs@springer.com}\\
\url{http://www.springer.com/gp/computer-science/lncs} \and
ABC Institute, Rupert-Karls-University Heidelberg, Heidelberg, Germany\\
\email{\{abc,lncs\}@uni-heidelberg.de}}

\end{comment}

% \author{Anonymized Authors}  %% Added for anonymized MICCAI submission
% \authorrunning{Anonymized Author et al.}
% \institute{Anonymized Affiliations \\
%     \email{email@anonymized.com}}

\author{Jintao Zhu\inst{1} \and Yi Gu\inst{2} \and Jiaxin Ma\inst{1,3}\thanks{Corresponding author.}}

% index{Zhu, Jintao}
% index{Gu, Yi}
% index{Ma, Jiaxin}

\authorrunning{J. Zhu et al.}

\institute{
Zhejiang CAS Angels Biotechnology Co. Ltd., China \and
Nara Institute of Science and Technology, Japan \and
OMRON SINIC X Corp., Japan \\
\email{jiaxin.ma@sinicx.com} 
}
  
\maketitle              % typeset the header of the contribution
\begin{abstract}
Automatic radiology report generation has the potential to assist radiologists by providing preliminary clinical descriptions. Despite recent progress in medical vision-language models, generated reports often contain factual inconsistencies and repetitive templated findings, indicating weak grounding to image evidence. Retrieval-augmented generation (RAG) improves grounding by conditioning on prior reports; however, existing end-to-end optimization suffers from representation inconsistency, as actively updated query representations diverge from stale historical keys. This mismatch destabilizes the retrieval space and disrupts supervision. We propose CARE (Clinically Aligned Retrieval Evidence), a multimodal framework introducing temporally coherent retrieval supervision. CARE maintains a shared memory queue populated by a slowly evolving momentum key encoder to ensure a stable representation space. We further introduce a disease-aware alignment objective that enforces diagnostic agreement between input images and retrieved reports to guide generation. Trained on IU-Xray and evaluated on the unseen MIMIC-CXR-RRG dataset, CARE significantly improves report quality. It nearly doubles clinical entity extraction performance in training-free adaptation settings and substantially reduces repetitive report collapse across multiple backbones. The source code is available at: \url{https://github.com/Levii-zhu/CARE}

\keywords{Radiology report generation \and Retrieval-augmented generation \and Vision-language models \and Chest X-ray.}
\end{abstract}
% Authors must provide keywords and are not allowed to remove this Keyword section.

\section{Introduction}

Automated radiology report generation aims to produce clinically grounded diagnostic descriptions from medical images, alleviating radiologists’ workload and reducing diagnostic variability \cite{jing2018automatic,chen2020generating}. A high-quality report must provide structured and precise interpretations of visual findings to support downstream therapeutic decisions \cite{kahn2009standardized}. Recent progress in multimodal large language models (MLLMs) has demonstrated strong biomedical visual understanding \cite{li2023llava,moor2023med}. Despite this, directly applying these models to radiology reporting remains challenging: generated reports often hallucinate findings or fall back to repetitive templates lacking patient-specific clinical details \cite{ji2023survey,umapathi2023med,zhang2025ccd}. Unlike generic image captioning, radiology reporting requires strict alignment between visual evidence and pathological interpretation \cite{langlotz2015radiology}, making even minor hallucinations clinically problematic.

Retrieval-Augmented Generation (RAG) introduces external clinical evidence by conditioning report generation on prior cases \cite{endo2021retrieval}. While traditional systems employ a frozen retriever, end-to-end RAG allows gradients from the generation likelihood to optimize the retrieval encoder \cite{lewis2020retrieval}. However, such dynamic optimization—particularly when using training queues without temporal constraints—may introduce representation inconsistency. As the query encoder is updated via backpropagation, incoming query representations can diverge from historical keys stored in the retrieval queue. This misalignment weakens the coherence of retrieval supervision: instead of forming reliable image–pathology associations, the generator may rely on frequent textual co-occurrence patterns invariant to retrieval noise. This ``shortcut learning'' \cite{geirhos2020shortcut} limits robustness and generalization across datasets, especially in medical settings where visual evidence must strictly ground diagnostic statements.

Motivated by these challenges, we propose CARE (Clinically Aligned Retrieval Evidence), a retrieval-grounded training framework designed to maintain coherent retrieval supervision during optimization. CARE adopts a MoCo-inspired architecture \cite{he2020momentum} with a gradient-updated query encoder and a slowly evolving momentum encoder, ensuring that historical keys in the memory queue reside in a smoothly evolving representation space. In addition, we introduce a Disease-Aware Alignment Objective using CheXbert \cite{smit2020chexbert} to enforce agreement in the diagnostic label space, encouraging the generator to condition on clinically compatible evidence rather than superficially similar text.

We train on the IU-Xray dataset \cite{demner2016preparing} and evaluate out-of-domain generalization via training-free adaptation on the unseen MIMIC-CXR benchmark \cite{johnson2019mimic}. \textbf{The contributions} of this work are threefold: 1) We propose CARE, a retrieval-grounded framework that improves retrieval consistency via a momentum encoder and shared memory queue, extending this paradigm to MLLMs. 2) We introduce a Disease-Aware Alignment Objective that enforces cross-modal alignment in the diagnostic label space, ensuring generated reports are guided by clinically compatible evidence. 3) Extensive evaluations demonstrate superior clinical efficacy on IU-Xray and robust out-of-domain generalization on unseen MIMIC-CXR. Empirically, CARE nearly doubles the clinical entity extraction performance of its base model in training-free adaptation settings and remains competitive with fully supervised models.

\begin{figure}
    \centering
    \includegraphics[width=1\linewidth]{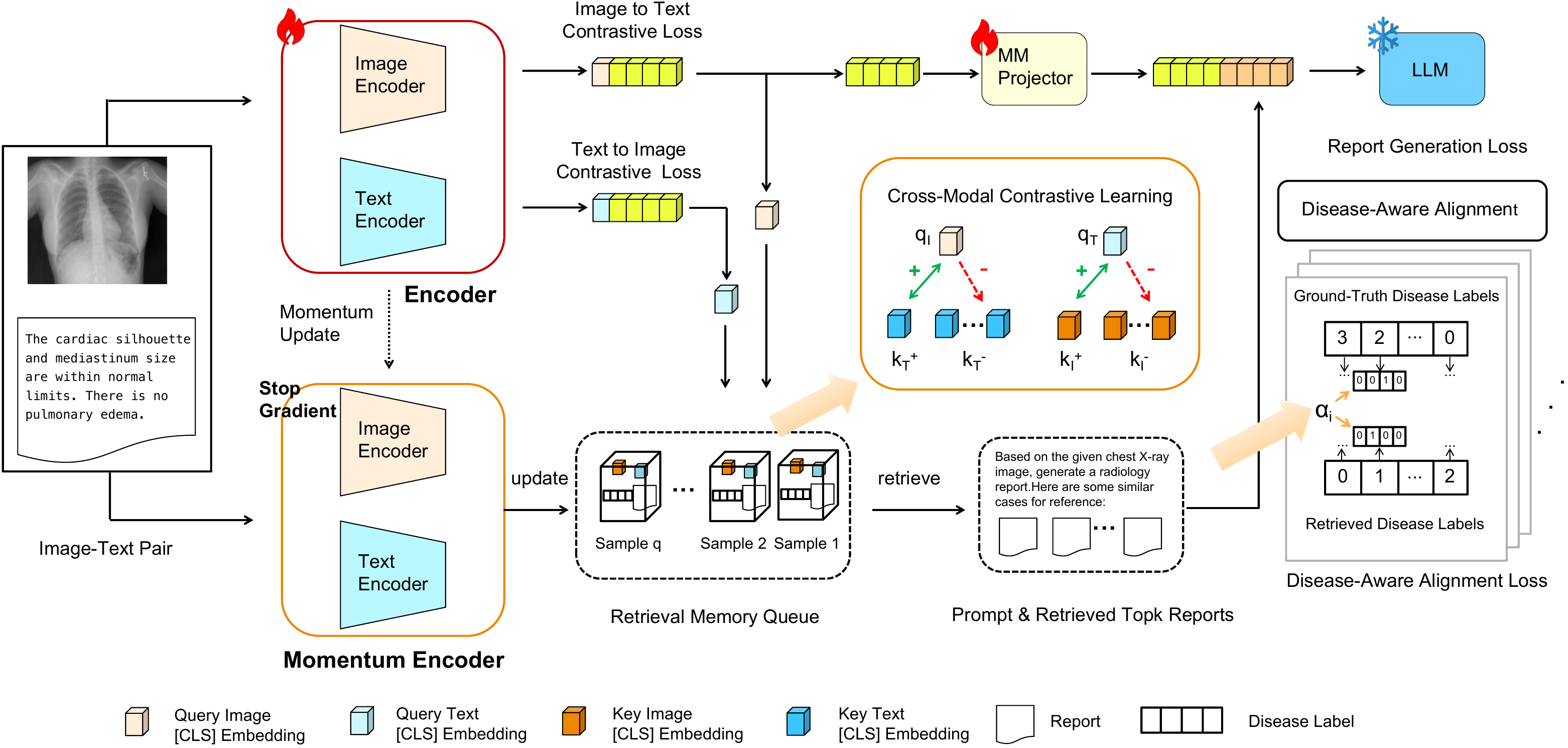}
    \caption{Overview of the CARE framework. A chest X-ray image is processed by the query encoder to extract query features $q_I$ and $q_T$, while the momentum key encoder (updated via exponential moving average) provides temporally coherent key representations $k_I$ and $k_T$ to populate a shared Retrieval Memory Queue. We enforce a Disease-Aware Alignment Loss using soft retrieval weights $\alpha_i$ to ensure the retrieved top-$K$ reports are diagnostically consistent with the visual input. Finally, the projected image features $H_{proj}$ and the retrieved clinical evidence $R$ are fed into a frozen LLM to autoregressively generate the diagnostic report.}
    \label{fig:placeholder}
\end{figure}

\section{Method}

As illustrated in Fig.~\ref{fig:placeholder}, CARE integrates a dual-encoder retrieval module with a frozen LLM, achieving consistent representation learning, disease-aware evidence alignment, and retrieval-grounded report generation.

\method{Consistent Memory Queue via Momentum Encoders}
To prevent the retrieval representation space from becoming inconsistent during active end-to-end optimization, CARE adopts a momentum-driven memory architecture \cite{he2020momentum}. Given an input image $I$ and its corresponding report $T$, a gradient-updated query encoder $f_q$ extracts query features $q_I \in \mathbb{R}^{d}$ and $q_T \in \mathbb{R}^{d}$. Concurrently, a slowly evolving momentum encoder $f_k$ processes the same inputs to produce key features $k_I$ and $k_T$. We maintain a First-In-First-Out (FIFO) dynamic memory queue $\mathcal{Q}$ of size $M$. For each historical sample, $\mathcal{Q}$ stores the momentum-encoded keys ($k_I, k_T$), the ground-truth disease label vector $y$, and the raw report text $r$. Crucially, the momentum encoder parameters $\theta_k$ are updated strictly via an exponential moving average (EMA) of the query parameters ($\theta_k \leftarrow m\theta_k + (1-m)\theta_q$). This mathematical constraint decouples the memory keys from abrupt backpropagation updates, ensuring that the historical representations in $\mathcal{Q}$ reside in a smoothly evolving, consistent space.

\method{Contrastive Retrieval Learning}
Building upon recent successes in cross-modal representation learning (e.g., ALBEF \cite{li2021albef}) and medical vision-language pre-training \cite{zhang2022convirt,wang2022medclip}, we optimize the retrieval space using the coherent keys established in $\mathcal{Q}$. Specifically, we apply a symmetric InfoNCE loss \cite{oord2018representation} to contrast the active queries against their corresponding positive keys, while pushing away negative keys sampled from both the dynamic memory queue and the current mini-batch. The objective is defined as:
\begin{equation}
\mathcal{L}_{contrast} = -\frac{1}{2} \sum_{v \in \{I, T\}} \log \frac{\exp(q_v \cdot k_{\bar{v}}^+ / \tau_{nce})}{\sum_{k \in \{k_{\bar{v}}^+\} \cup \mathcal{Q}_{\bar{v}} \cup \mathcal{B}_{\bar{v}}} \exp(q_v \cdot k / \tau_{nce})},
\end{equation}
where $v \in \{I, T\}$ denotes the query modality, and $\bar{v}$ denotes its cross-modal counterpart. For a given query $q_v$, $k_{\bar{v}}^+$ represents the positive key feature from the paired sample. The denominator computes the similarity over the positive key and a comprehensive set of negative keys $k$, drawn from the union of the cross-modal memory queue $\mathcal{Q}_{\bar{v}}$ and the current mini-batch $\mathcal{B}_{\bar{v}}$. By leveraging the momentum queue, this contrastive objective effectively decouples the negative sample size from the mini-batch limit while maintaining representation consistency.

\method{Disease-Aware Clinical Evidence Alignment}
For enforcing diagnostic consistency, we retrieve the top-$K$ candidates from $\mathcal{Q}$ based on cosine similarity $s_i = \text{sim}(q_I, k_{T_i})$ and assign soft weights via softmax relaxation as $\alpha_i = \exp(s_i / \tau_{align}) / \sum_{j=1}^K \exp(s_j / \tau_{align})$, where $\tau_{align}$ is a temperature hyperparameter controlling the sharpness of the retrieval weight distribution. Let $y$ and $y_{T_i}$ denote the clinical state vectors \cite{smit2020chexbert} of the query and the $i$-th retrieved sample. The alignment objective minimizes the expected diagnostic penalty computed by Mean Squared Error (MSE) as $\mathcal{L}_{align} = \sum_{i=1}^K \alpha_i \cdot \text{MSE}(\text{OneHot}(y), \text{OneHot}(y_{T_i}))$. Crucially, gradients propagate through $\alpha_i$ to the query encoder, coupling retrieval weighting with visual representation learning.

\method{Retrieval-Grounded Report Generation \& Optimization}
The frozen LLM is conditioned on the retrieved reports $R = \{r_1, \ldots, r_K\}$ and the image patch tokens $H_p$. Specifically, $H_p$ is mapped to the LLM's text embedding space via a trainable Multimodal (MM) Projector \cite{liu2023visual}, yielding the projected features $H_{proj}$. For seamless integration of visual and textual evidence, we construct the multimodal input using a fixed instruction prompt: \textit{``Based on the given chest X-ray image, generate a radiology report. Here are some similar cases for reference: [$R$]''}, where [$R$] represents the concatenated text of the top-$K$ retrieved reports. The generation loss is computed as the standard autoregressive negative log-likelihood $\mathcal{L}_{gen} = -\sum_{t} \log P(w_t \mid w_{<t}, H_{proj}, R)$, where $w_t$ denotes the $t$-th token of the ground-truth report and $w_{<t}$ represents all preceding tokens. During training, the LLM remains frozen, and the momentum encoders are updated strictly via exponential moving average. Only the query encoders and the MM Projector are updated by minimizing the joint objective. The three objectives respectively regularize representation consistency, clinical compatibility, and generative fidelity, combined as $\mathcal{L}_{total} = \mathcal{L}_{contrast} + \mathcal{L}_{align} + \mathcal{L}_{gen}$.

\section{Experiments}
\subsubsection{Datasets and evaluation metrics.}
CARE is evaluated under two settings: \textit{in-domain} performance and \textit{out-of-domain} generalization. 
IU-Xray \cite{demner2016preparing} serves as the primary training corpus and is evaluated using the official patient-level split. 
For out-of-domain assessment, we adopt the MIMIC-CXR-RRG benchmark \cite{zhang2025ccd,zhang2025libra}, a standardized evaluation subset derived from the official MIMIC-CXR test set \cite{johnson2019mimic}. 
This cross-dataset setting introduces substantial variations in disease prevalence, institutional reporting styles, and imaging protocols. To ensure rigorous generalization without prior exposure to the target corpus, we employ the LLaVA-Med \cite{li2023llava} backbone, whose pre-training data excludes MIMIC-CXR. All parameters optimized on IU-Xray remain frozen, and adaptation to the target reporting style is achieved solely by populating the external memory queue with text-only reports from MIMIC-CXR.We report standard natural language generation (NLG) metrics (BLEU, METEOR, ROUGE-L) \cite{papineni2002bleu,banerjee2005meteor,lin2004rouge}, together with clinically grounded evaluations, including RadGraph F1 and Exact Reward (RG-F$_1$, RG$_{\mathrm{ER}}$), CheXbert F1 across five CheXpert categories, and the CliQ score \cite{jain2021radgraph,smit2020chexbert,irvin2019chexpert,yu2023evaluating}, which penalizes clinically unsafe or contradictory statements.

\subsubsection{Implementation details.}
We instantiate CARE on LLaVA-Med \cite{li2023llava} and LLaVA-Rad \cite{chaves2024llavarad}. For fair comparison, we freeze the core LLM and optimize only the query encoder, multimodal projector, and momentum retrieval components. Models are trained on 8 NVIDIA GPUs for 20 epochs using AdamW \cite{loshchilov2017decoupled} (lr=$5\times10^{-5}$, batch size=32, bf16). Retrieval parameters follow the configuration of $K=5$, $m=0.999$, $|\mathcal{Q}|=1000$, and $\tau_{nce}=\tau_{align}=0.07$. Open-source baselines are locally re-evaluated using official weights unless otherwise noted.

% ====================================================================
% Table 1: IU-Xray Performance
% ====================================================================
\begin{table}[h!]
\centering
\caption{Performance evaluation on the IU-Xray dataset. Models are grouped by their exposure to the training set.}
\label{tab:eval_iuxray}
\resizebox{\textwidth}{!}{
    \begin{tabular}{@{} l | *{5}{c} | *{4}{c} @{}}
    \toprule
    \multicolumn{10}{c}{\textbf{Dataset: IU-Xray}} \\
    \midrule
    & \multicolumn{5}{c|}{\textbf{Clinical Metrics}} & \multicolumn{4}{c}{\textbf{Lexical Metrics}} \\
    \textbf{Model} & $^5$\textbf{Mi-F}$_1$ & $^5$\textbf{Ma-F}$_1$ & \textbf{RG-F}$_1$ & \textbf{RG}$_{\mathrm{ER}}$ & \textbf{CliQ}$_0$ ($\downarrow$) & \textbf{B-1} & \textbf{B-4} & \textbf{MTR} & \textbf{R-L} \\ 
    \midrule
    \multicolumn{10}{c}{\textit{Evaluation (Unseen IU-Xray)}} \\
    \midrule
    MedFlamingo \cite{moor2023med} (Few-shot) & 5.1 & 3.2 & 5.0 & 5.1 & 4.86 & 14.2 & 1.3 & 8.8 & 10.0 \\
    LLaVA-Med \cite{li2023llava} & 3.9 & 1.0 & 6.4 & 7.0 & 4.51 & 13.4 & 0.7 & 12.4 & 10.1 \\
    \midrule
    \multicolumn{10}{c}{\textit{Supervised Models (Either Pretrained or Finetuned on IU-Xray)}} \\
    \midrule
    XrayGPT \cite{thawkar2023xraygpt} & 12.2 & 12.3 & 30.4 & 32.4 & 3.02 & 32.3 & 5.6 & 23.9 & 24.1 \\
    R2GenGPT \cite{wang2023r2gengpt} & 3.9 & 3.5 & 24.8 & 24.8 & 3.27 & 38.2 & 12.8 & \textbf{30.9} & 24.6 \\ 
    EVCAP \cite{li2024evcap} & 11.2 & 5.4 & 20.2 & 32.1 & 3.72 & 16.8 & 3.3 & 25.2 & 16.5 \\
    LLaVA-Med (SFT) \cite{li2023llava} & 1.0 & 0.3 & 30.1 & 25.3 & 3.18 & 25.7 & 8.6 & 19.6 & 27.9 \\
    \textbf{CARE (LLaVA-Med)} & 20.4 & 15.4 & 27.5 & 29.5 & 3.17 & 30.3 & 6.9 & 24.7 & 24.0 \\ 
    LLaVA-Rad \cite{chaves2024llavarad} & 27.9 & \underline{23.9} & 28.5 & 30.0 & 3.03 & 37.0 & 8.9 & 25.3 & 27.3 \\
    LLaVA-Rad (SFT) \cite{chaves2024llavarad} & \underline{34.4} & 23.2 & \textbf{38.0} & \underline{34.0} & \textbf{2.55} & \underline{39.1} & \underline{13.3} & 28.0 & \textbf{34.4} \\
    \textbf{CARE (LLaVA-Rad)} & \textbf{35.1} & \textbf{26.9} & \underline{32.2} & \textbf{35.4} & \underline{2.75} & \textbf{40.7} & \textbf{14.6} & \underline{30.3} & \underline{31.9} \\ 
    \bottomrule
    \end{tabular}
}
\end{table}

% ====================================================================
% Figure 3 & 4: N-gram Diversity Plots
% ====================================================================
\begin{figure}[h!]
\centering
\begin{minipage}{0.48\linewidth}
  \centering
  \includegraphics[width=\linewidth]{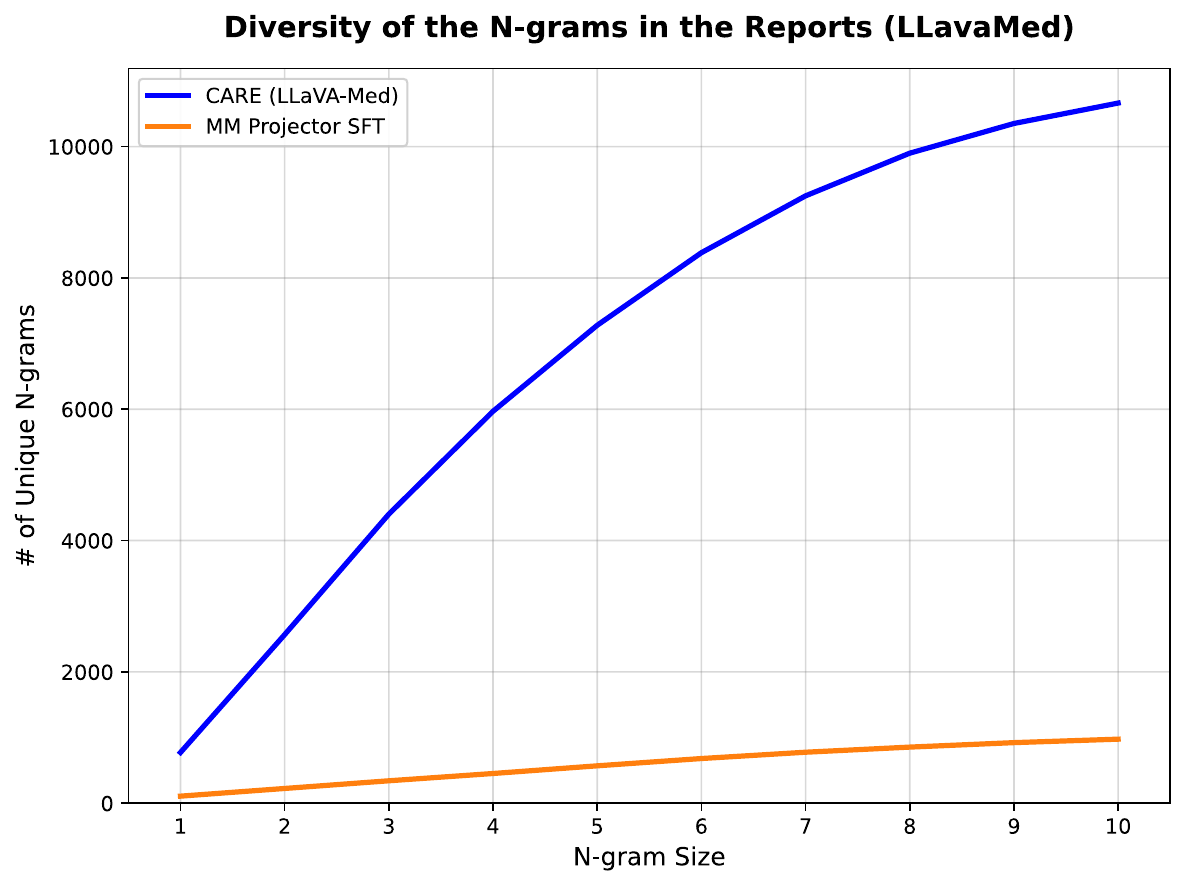}          
\end{minipage}\hfill
\begin{minipage}{0.48\linewidth}
  \centering
  \includegraphics[width=\linewidth]{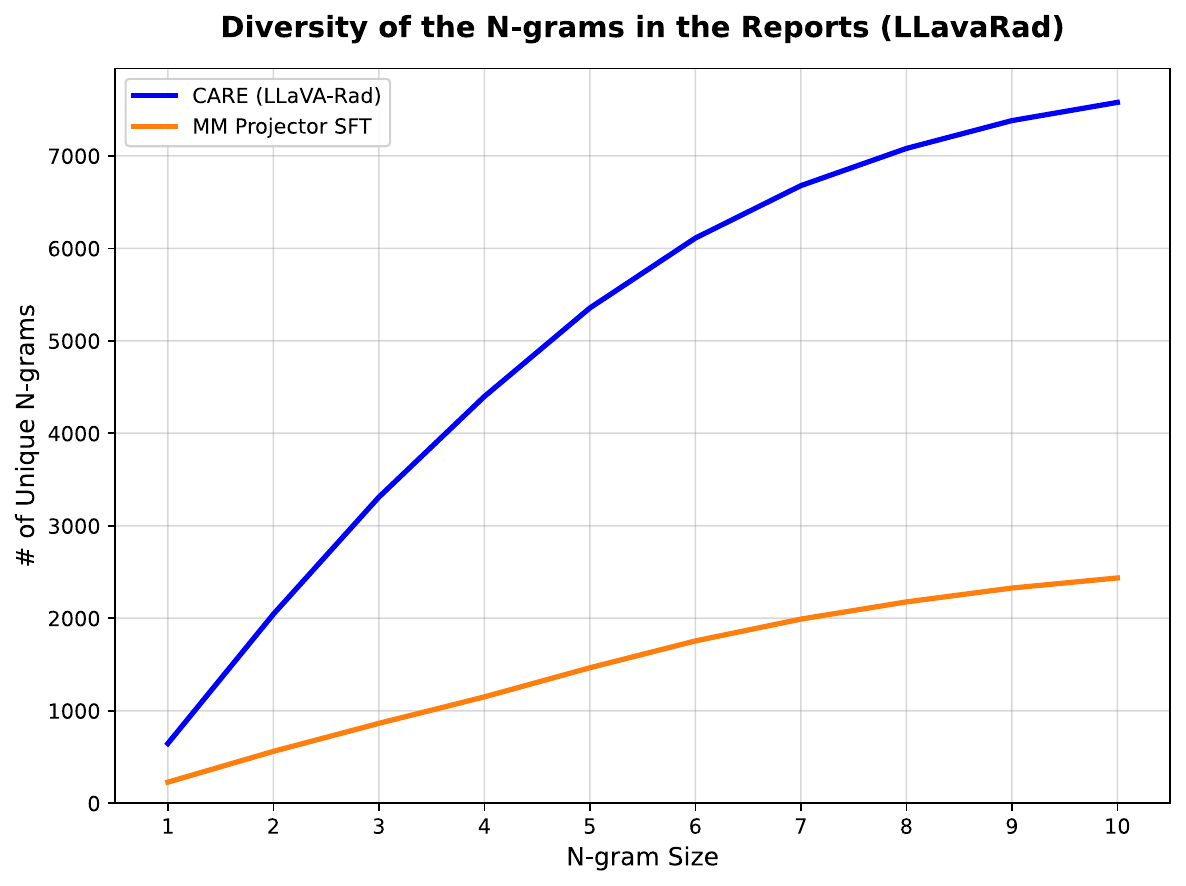}          
\end{minipage}
\caption{Cumulative count of unique N-grams generated across the test set. CARE maintains substantially higher vocabulary diversity}
\label{fig:ngram}
\end{figure}

\subsubsection{In-domain performance.}
Evaluation of CARE against established baselines on the IU-Xray dataset (Table~\ref{tab:eval_iuxray}) confirms its clinical efficacy. The comparisons cover dedicated medical vision-language models (XrayGPT \cite{thawkar2023xraygpt}, R2GenGPT \cite{wang2023r2gengpt}), standard Supervised Fine-Tuning (SFT) backbones, and the retrieval-augmented EVCAP \cite{li2024evcap}. Across both LLaVA-Med and LLaVA-Rad backbones, CARE establishes highly competitive and consistent performance. Notably, CARE effectively mitigates the severe mode collapse and loss of pathology detection often observed in standard SFT for general-domain models; for instance, the LLaVA-Med backbone sees $^5$Mi-F$_1$ surge from 1.0 (SFT) to 20.4, and exact entity matching (RG$_{\mathrm{ER}}$) from 25.3 to 29.5. Furthermore, when applied to a highly-specialized medical backbone (LLaVA-Rad), CARE continues to yield robust refinements over its SFT counterpart, reaching peak overall performance in core pathology detection ($^5$Mi-F$_1$ of 35.1, $^5$Ma-F$_1$ of 26.9) and lexical fluency (B-4 of 14.6). This mitigation of template collapse is further corroborated by our report diversity analysis (Fig.~\ref{fig:ngram}). Cumulative counts of unique N-grams generated across the test set reveal that, in contrast to standard SFT models which exhibit a dangerously flat diversity curve, CARE maintains a substantially higher diversity of expressions. Crucially, CARE increases the number of unique clinical entities extracted by RadGraph \cite{jain2021radgraph} in tandem with N-gram diversity, indicating that generation is grounded in diverse visual evidence rather than rigid linguistic templates.

% ====================================================================
% Table 2: MIMIC Cross-Dataset Evaluation
% ====================================================================
\begin{table}[h!]
\centering
\caption{Out-of-domain generalization on the unseen MIMIC-CXR-RRG benchmark. Baseline results for GPT-4V, MedFlamingo, and LLaVA are reported from \cite{chaves2024llavarad}. Best and second-best results under the training-free adaptation setting are highlighted in \textbf{bold} and \underline{underlined}, respectively.}
\label{tab:cross_mimic}
\resizebox{\textwidth}{!}{
    \begin{tabular}{@{} l | *{5}{c} | *{4}{c} @{}}
    \toprule
    \multicolumn{10}{c}{\textbf{Dataset: MIMIC-CXR-RRG}} \\
    \midrule
    & \multicolumn{5}{c|}{\textbf{Clinical Metrics}} & \multicolumn{4}{c}{\textbf{Lexical Metrics}} \\
    \textbf{Model} & $^5$\textbf{Mi-F}$_1$ & $^5$\textbf{Ma-F}$_1$ & \textbf{RG-F}$_1$ & \textbf{RG}$_{\mathrm{ER}}$ & \textbf{CliQ}$_0$ ($\downarrow$) & \textbf{B-1} & \textbf{B-4} & \textbf{MTR} & \textbf{R-L} \\ 
    \midrule
    \multicolumn{10}{c}{\textit{Supervised Models (Trained on MIMIC-CXR)}} \\
    \midrule
    XrayGPT \cite{thawkar2023xraygpt} & 39.5 & 30.0 & 19.7 & 18.1 & 3.66 & 30.3 & 5.9 & 19.1 & 21.9 \\
    R2GenGPT \cite{wang2023r2gengpt} & 22.7 & 19.2 & 17.1 & 17.6 & 3.68 & 32.3 & 7.8 & 23.3 & 20.5 \\
    LLaVA-Rad \cite{chaves2024llavarad} & 55.7 & 46.6 & 21.2 & 20.7 & 3.41 & 33.4 & 9.7 & 23.0 & 25.1 \\ 
    \midrule
    \multicolumn{10}{c}{\textit{Evaluation (Unseen MIMIC-CXR)}} \\
    \midrule
    GPT-4V \cite{openai2023gpt4v} & 25.8 & \underline{19.6} & \textbf{13.2} & -- & -- & 16.4 & \underline{1.9} & -- & 13.2 \\
    MedFlamingo \cite{moor2023med} (Fewshot) & 21.1 & 12.1 & 9.2 & \underline{7.1} & 4.37 & 10.6 & 1.3 & 9.6 & 14.4 \\
    LLaVA \cite{liu2023visual} & 23.4 & 17.5 & 4.5 & -- & -- & 21.0 & 1.3 & -- & 13.8 \\
    LLaVA-Med \cite{li2023llava} & \underline{35.2} & 17.5 & 7.0 & 6.3 & \underline{4.26} & \underline{23.2} & 1.2 & \underline{12.0} & \underline{15.6} \\
    \textbf{CARE (LLaVA-Med)} & \textbf{37.7} & \textbf{30.4} & \underline{13.0} & \textbf{13.2} & \textbf{3.88} & \textbf{31.4} & \textbf{4.3} & \textbf{17.3} & \textbf{17.8} \\
    \bottomrule
    \end{tabular}
}
\end{table}

% ====================================================================
% Figure 5: Qualitative Case Study
% ====================================================================
\begin{figure}[t!]
    \centering
    \includegraphics[width=0.8\linewidth]{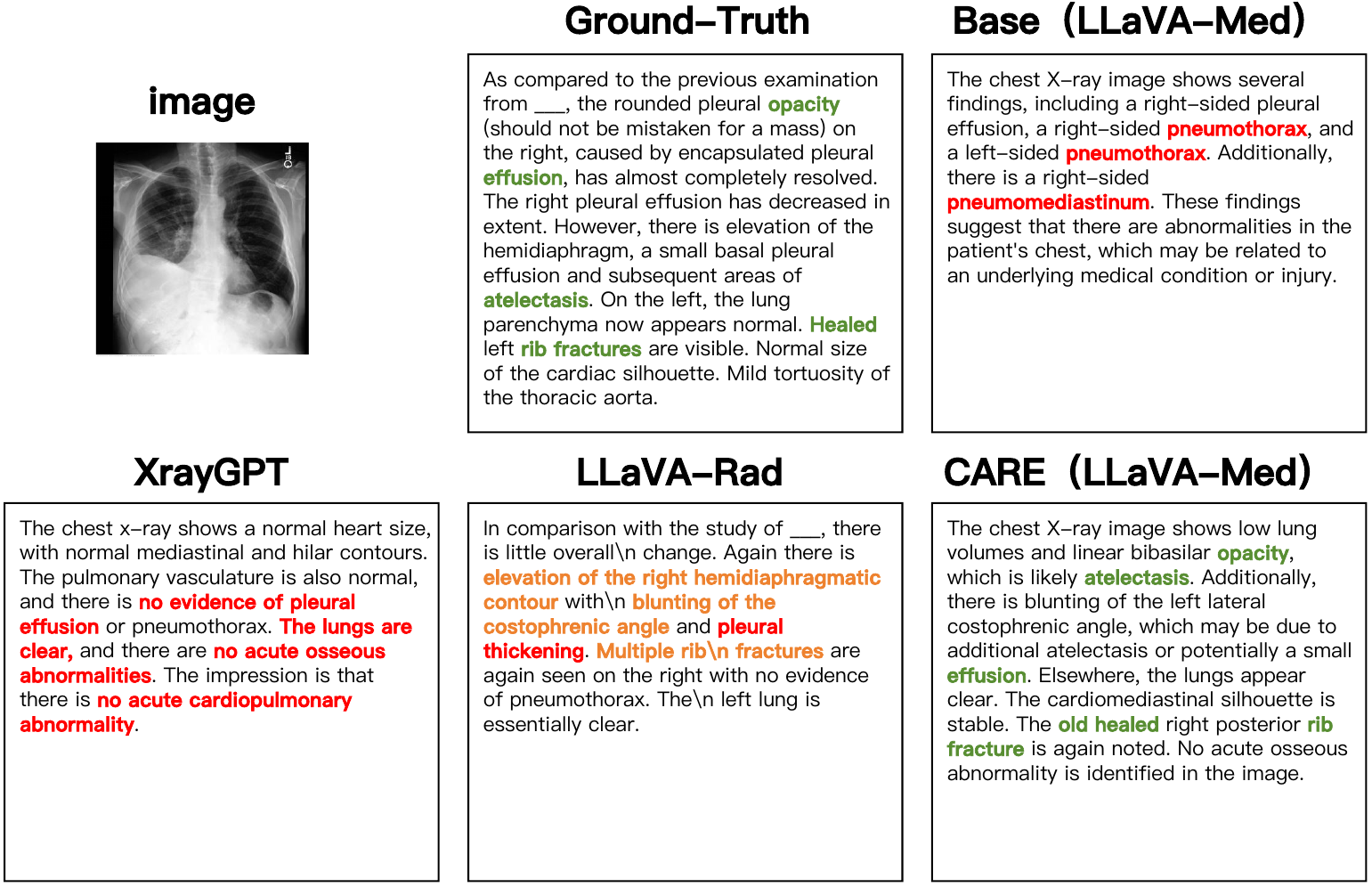} 
    \caption{Qualitative comparison under the training-free adaptation setting. Unlike baselines that suffer from mode collapse (e.g., outputting rigid ``clear lungs'' templates) or severe hallucinations (e.g., inventing pneumothorax), CARE effectively aligns with genuine clinical pathology, correctly identifying atelectasis, small effusion, and the subtle ``old healed'' attribute of the rib fracture.}
    \label{fig:qualitative}
\end{figure}

\subsubsection{Out-of-domain generalization.}
Evaluation of whether CARE captures invariant diagnostic semantics—rather than overfitting to dataset-specific patterns—is conducted via out-of-domain assessment on the MIMIC-CXR-RRG benchmark \cite{johnson2019mimic} (Table~\ref{tab:cross_mimic}). For training-free adaptation, all IU-Xray optimized parameters remain frozen. Leveraging RAG's plug-and-play nature, report-style adaptation is achieved simply by populating the memory queue with 500 randomly sampled text-only reports from MIMIC-CXR-RRG. As inference relies solely on cross-modal retrieval, this requires no target-dataset images or labels. Unlike specialized medical baselines (e.g., LLaVA-Rad \cite{chaves2024llavarad}, XrayGPT \cite{thawkar2023xraygpt}, and R2GenGPT \cite{wang2023r2gengpt}) that inherently include MIMIC-CXR in their training corpora, the LLaVA-Med \cite{li2023llava} backbone was never exposed to MIMIC-CXR data. Evaluated under this training-free domain adaptation setting, CARE demonstrates robust generalization, nearly doubling the clinical entity extraction performance of the LLaVA-Med baseline (RG-F1 \cite{jain2021radgraph} improving from 7.0 to 13.0). Furthermore, as qualitatively demonstrated in Figure~\ref{fig:qualitative}, CARE effectively overcomes the memorization of dataset-specific lexical priors, successfully identifying subtle clinical pathologies while baseline models suffer from severe mode collapse.

% ====================================================================
% Table 3: Ablation Study
% ====================================================================
\begin{table}[h!]
\centering
\caption{Ablation study evaluating the step-wise contributions of CARE components using the LLaVA-Med \cite{li2023llava} backbone on the IU-Xray dataset.}
\label{tab:ablation}
\resizebox{\textwidth}{!}{
    \begin{tabular}{@{} l | *{5}{c} | *{4}{c} @{}}
    \toprule
    \multicolumn{10}{c}{\textbf{Dataset: IU-Xray}} \\
    \midrule
    & \multicolumn{5}{c|}{\textbf{Clinical Metrics}} & \multicolumn{4}{c}{\textbf{Lexical Metrics}} \\
    \textbf{Ablation Setting} & $^5$\textbf{Mi-F}$_1$ & $^5$\textbf{Ma-F}$_1$ & \textbf{RG-F}$_1$ & \textbf{RG}$_{\mathrm{ER}}$ & \textbf{CliQ}$_0$ ($\downarrow$) & \textbf{B-1} & \textbf{B-4} & \textbf{MTR} & \textbf{R-L} \\ 
    \midrule
    \multicolumn{10}{c}{\textit{Backbone: LLaVA-Med}} \\
    \midrule
    Pre-trained Base & 3.9 & 1.0 & 6.4 & 7.0 & 4.51 & 13.4 & 0.7 & 12.4 & 10.1 \\
    + In-batch CRL & 13.8 & 8.5 & 25.4 & 28.9 & 3.44 & 22.0 & 3.8 & 23.5 & 19.9 \\
    + SFT (MM Projector) \cite{liu2023visual} & 14.6 & 12.2 & 26.3 & 29.0 & \underline{3.20} & 28.1 & 5.5 & 24.3 & 22.8 \\
    + Disease-Aware Alignment & \underline{14.9} & \underline{12.4} & \underline{26.9} & \underline{29.3} & 3.22 & \underline{28.2} & \underline{6.6} & \underline{24.6} & \underline{23.1} \\
    $\rightarrow$ Momentum Memory (\textbf{CARE}) \cite{he2020momentum} & \textbf{20.4} & \textbf{15.4} & \textbf{27.4} & \textbf{29.5} & \textbf{3.17} & \textbf{30.3} & \textbf{6.9} & \textbf{24.7} & \textbf{24.0} \\
    \bottomrule
    \end{tabular}
}
\end{table}

\subsubsection{Ablation study.}
We conduct an ablation study on the LLaVA-Med \cite{li2023llava} backbone to analyze the incremental contributions of CARE components (Table~\ref{tab:ablation}). Starting from the \textit{Pre-trained Base}, we first introduce retrieval-augmented generation optimized via In-batch Contrastive Retrieval Learning (+ In-batch CRL), where training relies solely on in-batch negatives without a memory queue. The retriever is trained within the batch but remains fixed at inference. We then incorporate Supervised Fine-Tuning (+ SFT) to optimize the multimodal projector for end-to-end report generation, which substantially improves clinical extraction (e.g., RG-F$_1$ reaching 26.3). However, in-batch sampling limits the diversity of retrieval supervision and does not provide a temporally consistent representation space for dynamic optimization. Adding the Disease-Aware Alignment objective further enforces diagnostic compatibility between images and retrieved reports, yielding consistent gains. Finally, replacing in-batch sampling with a momentum-driven memory queue ($\rightarrow$ Momentum Memory, \textbf{CARE}) introduces a dynamically maintained yet temporally stable retrieval space. This design enlarges the negative pool beyond batch constraints while ensuring smooth representation evolution during joint training. As a result, CARE achieves the best overall clinical performance, demonstrating the importance of coherent and stable retrieval supervision.

\section{Conclusion}
We introduced CARE, a retrieval-grounded framework mitigating representation inconsistency for end-to-end radiology report generation. By integrating a momentum memory queue and a Disease-Aware Alignment Objective, CARE ensures reports are driven by clinically compatible visual evidence rather than dataset-specific priors. Evaluations demonstrate that CARE disrupts the shortcut learning \cite{geirhos2020shortcut} and template collapse typical of conventional models, effectively preventing static memorization. Consequently, it substantially increases N-gram diversity and nearly doubles clinical entity extraction performance in training-free adaptation settings. Future work will integrate structured medical knowledge graphs for complex diagnostic reasoning and utilize Reinforcement Learning from Human Feedback (RLHF) to align generation with expert preferences.

\bibliographystyle{splncs04}
\bibliography{references}

\end{document}